\documentclass[conference,10pt,letterpaper]{IEEEtran}

\usepackage[T1]{fontenc}
\usepackage{mathptmx}
\usepackage[table]{xcolor}
\usepackage{graphicx}
\usepackage{amsmath,amssymb}
\usepackage{booktabs,multirow,tabularx,colortbl}
\usepackage[most]{tcolorbox}
\usepackage{caption}
\usepackage{listings}
\usepackage{fix-cm}
\usepackage[numbers,sort&compress]{natbib}
\usepackage[hyphens]{url}

\newcommand{\model}{Rule2Referee}
\definecolor{myorange}{RGB}{240,100,50}

\definecolor{promptheadbg}{HTML}{DCE6F2}
\definecolor{promptbg}{HTML}{FAFBFC}
\definecolor{promptframe}{HTML}{9AA8BD}
\DeclareCaptionFormat{promptbar}{%
  \colorbox{promptheadbg}{%
    \parbox{\dimexpr\linewidth-2\fboxsep\relax}{#1#2#3}}}
\lstdefinestyle{tpp_promptstyle}{%
  basicstyle=\ttfamily\fontsize{5.8pt}{5.5pt}\selectfont,
  backgroundcolor=\color{promptbg},
  frame=lrb, rulecolor=\color{promptframe}, framesep=2pt,
  xleftmargin=2.4pt, xrightmargin=2.4pt,
  columns=fullflexible, keepspaces=true,
  breaklines=true, breakatwhitespace=true, breakindent=8pt,
  abovecaptionskip=0pt, belowcaptionskip=0pt,
  aboveskip=2pt, belowskip=0pt,
  moredelim=[is][\bfseries]{|}{|}}
\definecolor{promptblue}{HTML}{7198A6}
\definecolor{promptred}{HTML}{C65B57}
\definecolor{linkblue}{rgb}{0.21,0.49,0.74}
\usepackage[breaklinks,colorlinks,allcolors=linkblue]{hyperref}
\hypersetup{%
  pdftitle={Rule2Referee: An Efficient Referee Framework for Functional Fitness via Rulebook and Video Alignment},
  pdfauthor={Fan Li; Zhengyi Lu; Lanyu Xu; Arun Iyengar; Yao Qiang}%
}

\title{Rule2Referee: An Efficient Referee Framework for Functional Fitness via Rulebook and Video Alignment}
\author{%
  \IEEEauthorblockN{Fan Li\textsuperscript{1*}, Zhengyi Lu\textsuperscript{1*},
  Lanyu Xu\textsuperscript{1}, Arun Iyengar\textsuperscript{2},
  Yao Qiang\textsuperscript{1}}%
  \IEEEauthorblockA{\textsuperscript{1}Department of Computer Science and Engineering, Oakland University, Rochester Hills, USA\\
  \textsuperscript{2}Intelligent Data Management and Analytics LLC, USA}%
}

\begin{document}
\twocolumn[{%
  \renewcommand\twocolumn[1][]{#1}
  \maketitle
  \vspace{-10pt}
  \begin{center}
    \includegraphics[width=0.94\textwidth]{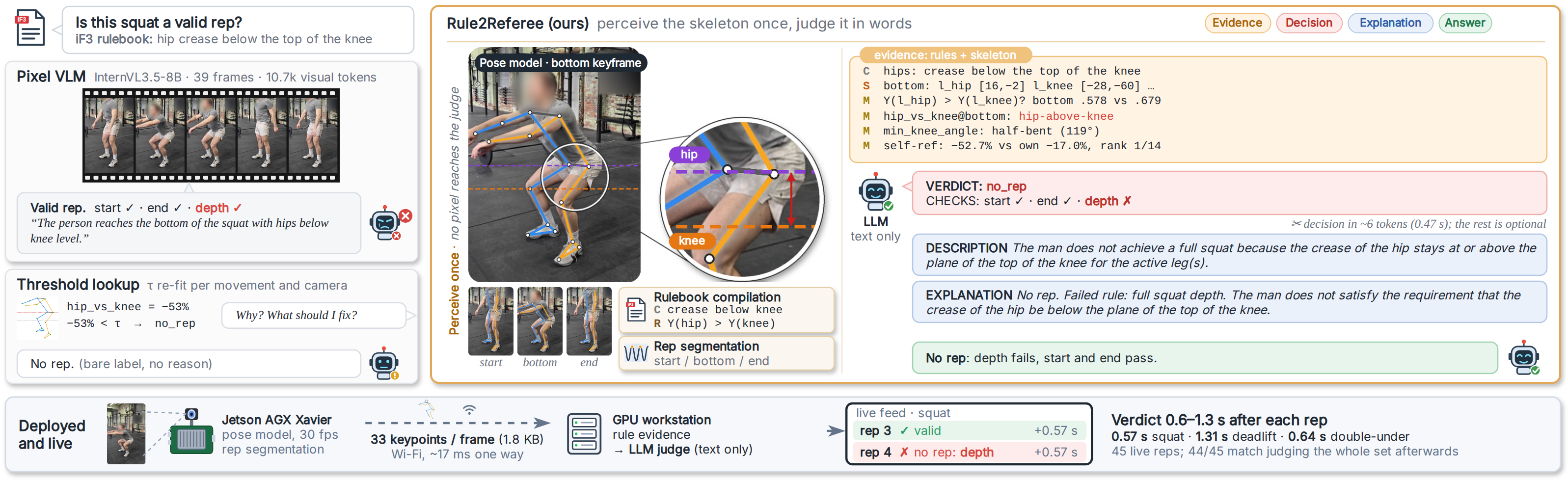}
    \captionof{figure}{Refereeing a shallow squat. General Vision-Language Models~\cite{internvl35}
    struggle with fine-grained movement assessment, while threshold-based methods~\cite{saha2026kd}
    lack explainability. \model{} aligns rulebooks with movement videos to construct rule-linked
    evidence, enabling accurate, efficient, and consistent rep assessment.}
    \label{fig:teaser}
  \end{center}
}]
\begingroup
\renewcommand{\thefootnote}{*}
\footnotetext{Equal contribution. Email: \{fanli,zhengyilu\}@oakland.edu.
}
\endgroup
\begin{abstract}
\bfseries
In functional fitness, rulebooks define movement boundaries and validity requirements, providing consistent standards for repetition (rep) segmentation and assessment. Existing segmentation methods rely on learned periodic patterns or manually defined procedures that may not align with rulebooks. General Vision-Language Models (VLMs) struggle to capture fine-grained movement and link rules to visual evidence, while existing coaching frameworks often rely on human-defined features or evaluation procedures, risking rule-inconsistent assessments. Moreover, processing numerous video frames incurs high token and computational overhead. To this end, we propose~\model{}, an efficient referee framework aligning rulebooks with videos for automated rep segmentation and consistent assessment. A constrained Large Language Model (LLM)-based compilation derives a movement-specific Temporal Phase Pattern (TPP) from rulebooks. A general matching method aligns TPP with kinematic trends to locate rep boundaries and rule-aligned keyframes. Then, a compact, rule-linked evidence enables efficient LLM assessment. Experiments across multiple datasets show a 22.7\% relative reduction in rep counting nMAE on RepCountA and an improvement of 6.2 points in valid rep assessment F1 on CFRep over the best baselines. \model{} uses 3.7$\times$ fewer input tokens than video-based VLMs with higher accuracy. A collaborative edge deployment on Jetson Xavier and GPU workstation demonstrates~\model{}'s practical feasibility.
\end{abstract}

\section{Introduction}
\label{sec:intro}
In competitive sports, rehabilitation, and other standardized activities, rulebooks define movement start and end conditions and key requirements for assessing validity~\cite{if3rulebook}. These publicly available standards provide consistent guidelines for participants and evaluators, making assessment decisions easier to follow and verify. Therefore, enabling AI-based frameworks to apply rulebooks is essential for reliable movement assessment.
However, existing methods still face challenges in aligning rules with movement videos. General Vision-Language Models (VLMs) can jointly process textual rules and videos, but often struggle to capture fine-grained movement details~\cite{li2026ma, tu2026favor} and link specific rules to visual evidence~\cite{panchal2024say}, as shown in Fig.~\ref{fig:teaser}. Recent VLM- and large language model (LLM)-based movement assessment frameworks~\cite{xing2025llm, ji2026biocoach, ma2026agentcoach} often rely on manually predefined kinematic features or evaluation procedures rather than deriving them from rulebooks, potentially causing inconsistencies with official standards and limiting generalizability.

In this work, we focus on functional fitness due to its well-defined and well-maintained movement standards. Unlike traditional Action Quality Assessment (AQA) tasks that evaluate the overall quality of a movement sequence~\cite{zahan2024learning, parmar2019action, xu2025language}, functional fitness typically involves multiple repetitions (reps) of the same movement, requiring each rep to be segmented and individually assessed against specific rules.
Existing methods have limitations in supporting general and adaptive rep segmentation. Learning-based methods~\cite{abedi2023rehabilitation, hu2022transrac} detect reps through learned periodic patterns that may not align with rulebook-defined boundaries. Rule-based methods~\cite{sousa2026movement} use predefined movement conditions but often require manual configuration for each movement. These gaps highlight three challenges in aligning movement rules with video for rep segmentation and validity assessment. \textbf{Challenge 1:} How to automatically derive movement-specific temporal patterns from rulebooks? These patterns should capture key movement states and their temporal order without manual configuration. \textbf{Challenge 2:} How to align rule-derived patterns with observed motion to locate rep boundaries and rule-aligned keyframes? The patterns define movement states but not their locations in video. \textbf{Challenge 3:} How to achieve accurate and efficient rep assessment? Processing numerous video frames with VLMs is computationally expensive.

To address these challenges, we propose~\model{}, an efficient referee framework for functional fitness that aligns rulebooks with movement videos to support automated rep segmentation and consistent assessment. Specifically, we use constrained LLM-based compilation to derive Temporal Phase Pattern (TPP) with posture anchors and ordered transitions from the rulebook. 
A general matching method then aligns TPP with frame-level kinematic trends to locate rep boundaries and rule-aligned keyframes. This process automatically adapts to new or updated movement rules without manually redesigning segmentation procedures.
By separating segmentation from validity assessment, we construct compact, rule-linked evidence from the localized keyframes and provide it to an LLM for rep assessment. This reduces input tokens while preserving essential information for accurate and efficient assessment. Our main contributions are summarized as follows:
\begin{itemize}
    \item We propose~\model{}, an efficient referee framework that aligns rulebooks with videos for automated rep segmentation and consistent assessment.
    \item We develop an integrated pipeline that compiles rulebooks into TPP, aligns TPP with frame-level kinematic trends to locate rep boundaries and rule-aligned keyframes, and constructs rule-linked evidence for efficient and accurate rep assessment.
    \item We evaluate our framework across multiple datasets, achieving strong rep segmentation performance, a 22.7\% relative reduction in rep counting nMAE on RepCountA, and an improvement of 6.2 points in valid rep assessment F1 on CFRep. \model{} uses 3.7$\times$ fewer input tokens than video-based VLMs with higher accuracy.
    \item We deploy~\model{} collaboratively on a Jetson AGX Xavier and a GPU workstation, demonstrating practical feasibility for functional fitness refereeing.
\end{itemize}

\section{Related work}
\label{sec:related}
\begin{table}[t]
\centering
\caption{Comparison of \model{} with existing movement assessment frameworks.}
\label{tab:comparison}
\scriptsize
\setlength{\tabcolsep}{2.5pt}
\renewcommand{\arraystretch}{1.15}
\setlength{\aboverulesep}{1.5pt}
\setlength{\belowrulesep}{1.5pt}

\newcommand{\yes}{\cellcolor{green!22}$\checkmark$}
\newcommand{\hdr}[2]{%
\begin{tabular}{@{}c@{}}
#1\\[-1pt]#2
\end{tabular}}

\resizebox{\columnwidth}{!}{%
\begin{tabular}{@{}lccccc@{}}
\toprule
\textbf{Comparison Dimension}
& \hdr{LLM-FMS}{\cite{xing2025llm}}
& \hdr{BioCoach}{\cite{ji2026biocoach}}
& \hdr{AgentCoach}{\cite{ma2026agentcoach}}
& \hdr{KD-Judge}{\cite{saha2026kd}}
& \hdr{\textbf{\model{}}}{\textbf{(Ours)}} \\
\midrule

Direct rulebook-based criteria
& & & & \yes & \yes \\

\cellcolor{black!5}Rule-aligned rep segmentation
& & & & \yes & \yes \\

Sparse keyframe evidence
& \yes & & \yes & & \yes \\

\cellcolor{black!5}No fixed-threshold assessment
& \yes & & & & \yes \\

Error explanations
& \yes & \yes & \yes & & \yes \\

\bottomrule
\end{tabular}%
}
\end{table}

\noindent \textbf{Rep counting and segmentation.}
Tab.~\ref{tab:comparison} compares existing movement assessment frameworks with~\model{} across key capabilities.
In functional fitness, validity assessment requires first segmenting each rep. Existing rep counting methods mainly estimate the total number of reps. RepNet~\cite{dwibedi2020counting} learns periodicity through temporal self-similarity, while ESCounts~\cite{sinha2024every} predicts a density map using video exemplars. Neither directly predicts rep boundaries. DeTRC~\cite{ma2026efficient} predicts rep intervals using dynamic queries, while MDL~\cite{sousa2026movement} counts reps using manually defined movement phases. But, these methods do not directly consider rulebook-defined boundaries. Other methods focus on rep segmentation. AIFit~\cite{fieraru2021aifit} uses pose similarity and autocorrelation, while BioCoach~\cite{ji2026biocoach} detects cycles through joint-angle peaks and valleys. AgentCoach~\cite{ma2026agentcoach} aligns movements with reference reps using DTW. KD-Judge~\cite{saha2026kd} extracts kinematic features from rulebooks using LLMs but relies on manually designed boundary detection functions. 
Instead, a general matching method in~\model{} aligns rulebook-derived TPPs with kinematic trends, enabling automatic rule-aligned rep segmentation and counting.

\begin{figure*}[t]
\centering
\includegraphics[width=\textwidth]{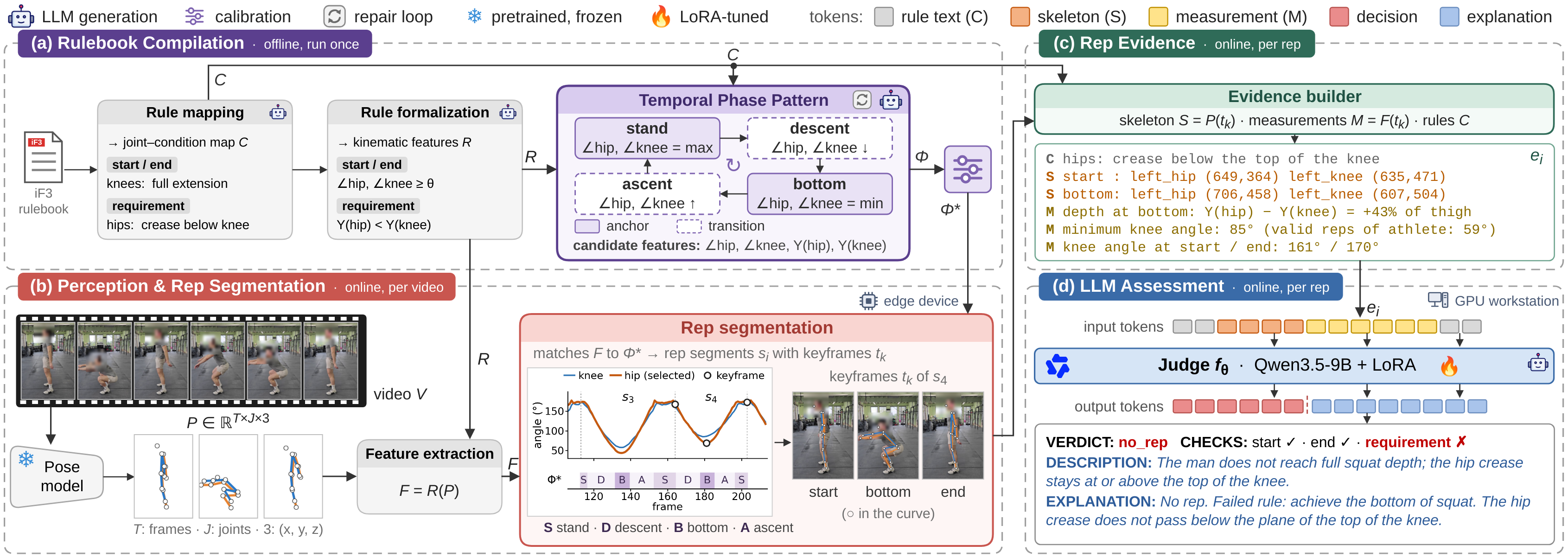}
\caption{
Overview of~\model{} using a squat as an example. (a) Rulebook Compilation: A three-stage compilation to derive TPP from the rulebook. (b) Perception and Rep Segmentation: Matches video-derived kinematic trends with calibrated TPPs to locate reps and rule-aligned keyframes. (c) Rep Evidence: Constructs keyframe evidence from rules, skeletons, and kinematic measurements. (d) LLM Assessment: Predicts rep validity and generates rule-based explanations.
}
\label{fig:arch}
\end{figure*}
\noindent \textbf{Language models for movement assessment.}
Video-based AQA typically predicts an overall quality score~\cite{yin2025aqasurvey}. Recent studies also generate movement feedback and explanations~\cite{zhang2024nae,li2024techcoach,ashutosh2025expertaf}.  General VLMs can directly analyze movement videos, but often struggle with fine-grained motion details and rule-based judgment~\cite{freitas2026vlmaqa,xu2026refereebench}. Other methods use structured motion information for LLM/VLM-based assessment. LLM-FMS~\cite{xing2025llm} uses human-defined kinematic features and scoring criteria for LLM assessment. BioCoach~\cite{ji2026biocoach} combines visual embeddings and biomechanical constraints to generate VLM-based feedback. AgentCoach~\cite{ma2026agentcoach} extracts coaching points from tutorial videos and uses reference-based kinematic checks for LLM feedback. These methods rely on predefined features or references, which may lead to inconsistencies with official movement rules. 
Our rule-linked evidence design in~\model{} aligns keyframe information with rulebook requirements, enabling accurate and consistent assessment.

\section{Method}
\label{sec:method}
We propose~\model{}, an efficient referee framework that aligns rulebooks with videos for automated rep segmentation and consistent assessment. Given an untrimmed video $V$ of an athlete performing a known movement and movement standards, our goal is to segment each rep and assess its validity according to movement rules. 
Movement standards are divided into three categories: rep start, rep end, and rep requirements. For each rep, the framework outputs its temporal boundaries $s_i$ and assessment results, including a validity decision, per-category rule checks, a movement description, and a rule-based explanation.

As illustrated in Fig.~\ref{fig:arch}, \model{} first compiles text-based movement standards into a joint-condition map $C$, formalized kinematic feature rules $R$, and TPP $\Phi$. Given the input video, a pose estimation model extracts keypoints $P$. The formalized rules $R$ are then used to extract kinematic features $F=R(P)$ from these keypoints. Matching these kinematic signals with calibrated TPP $\Phi^*$ identifies rep boundaries $s_i$ and rule-aligned keyframes $t_{i,k}$. For each rep, the framework combines the mapped rules $C$, keyframe skeletons $P(t_{i,k})$, and kinematic measurements $F(t_{i,k})$ to construct rule-linked evidence $e_i$. Finally, an LLM judge uses this evidence to evaluate individual requirements and generate the assessment. Sec.~\ref{sec:method:rulebook} addresses Challenge 1 by compiling rulebooks into TPP. 
Sec.~\ref{sec:method:perception} addresses Challenge 2 by aligning these patterns with video to locate rep boundaries and rule-aligned keyframes. Sec.~\ref{sec:method:evidence} and Sec.~\ref{sec:method:judge} address Challenge 3 through rule-linked evidence construction and efficient LLM-based validity assessment.

\subsection{Rulebook compilation}
This module performs a three-stage LLM-based compilation process only once offline for all movements. 
\label{sec:method:rulebook}

\noindent \textbf{Rule mapping and formalization.}
We adopt an existing method~\cite{saha2026kd} for rule mapping and formalization, as shown in Fig.~\ref{fig:arch}(a). First, we use Retrieval-Augmented Generation (RAG)~\cite{lewis2020retrieval} to retrieve movement-specific rules from the rulebook. 
Through prompt engineering, these rules are mapped into a hierarchical rule set $C = \{c_i \rightarrow \{b_{i,j}:h_{i,j}\}_{j=1}^{n_i}\}_{i=1}^{3}$, where $c_i$ represents one of the three standard categories, and $n_i$ denotes the number of rules in category $c_i$. Each rule maps a body part or equipment $b_{i,j}$ to its corresponding movement condition $h_{i,j}$.
Next, we use Chain-of-Thought (CoT)~\cite{wei2022chain} prompting to convert $C$ into a formalized kinematic rule set $R = \{c_i \rightarrow \{b_{i,j}:r_{i,j}\}_{j=1}^{n_i}\}_{i=1}^{3}$, where $r_{i,j}=(p_{i,j},k_{i,j})$ specifies the relevant keypoints or equipment $p_{i,j}$ and a computable kinematic condition $k_{i,j}$ based on features such as joint angles and relative positions. This process automatically derives kinematic features from the rulebook without manual feature design~\cite{xing2025llm}.

\noindent \textbf{Temporal phase pattern.} 
Prior work uses pretrained LLMs to generate temporal descriptions of actions~\cite{qian2025beyond}. In contrast, to address Challenge 1, we develop a constrained TPP generation method that automatically derives fine-grained temporal patterns from movement rulebooks.
It takes the text rules $C$ and the kinematic rule set $R$ as inputs. 
First, the program extracts kinematic measurements $k_{i,j}$ in $R$ and builds a kinematic feature list. The list preserves the calculation definition and rule source. The LLM can only select features from this list without introducing new measurements or modifying the definitions.
Then, we use example-guided prompting with explicit feature-selection and output-format constraints. Based on $C$, the LLM determines the phase order, using start/end rules as boundary anchors and movement requirements as necessary intermediate anchors. It then selects relevant kinematic features from the provided list to describe each phase. Since rulebooks do not specify all transitions, the LLM infers feature trends between adjacent anchors based on movement descriptions. 
The generated TPP is defined as $\Phi = (\mathrm{anc}_0,\mathrm{trans}_1,\mathrm{anc}_1,\ldots,\mathrm{trans}_L,\mathrm{anc}_L)$, where $L$ denotes the number of transitions. Each anchor specifies the states of selected kinematic features $k_{i,j}$ (e.g., maximum or minimum), while each transition describes their trends (e.g., decreasing or increasing). As shown in Fig.~\ref{fig:arch}(a), a squat TPP assigns maximum and minimum states to the hip angle at standing and bottom anchors, with decreasing and increasing transitions between these anchors. The detailed prompt is provided in Listing~\ref{lst:tpp_prompt}. This process supports new movements and rule updates, keeping LLM assessment standards up to date.
\begin{lstlisting}[
    style=tpp_promptstyle,
    float=t,
    caption={Prompt template for TPP inference},
    label={lst:tpp_prompt},
    escapeinside={(*@}{@*)}
]
(*@\textbf{|[System]|}@*)
You are a movement-cycle analyzer. Infer the phase sequence of one repetition from movement rules and predefined features.

(*@\textbf{1. Movement Interpretation}@*)
    Use rule text to determine movement requirements
    and feature definitions for measurements. 
    Do not invent features or modify their formulas.

(*@\textbf{2. Rule Section Roles}@*)
    Use rule sections by role:
    - rep_start / rep_end: first/last anchor.
    - rep_requirements: necessary intermediate states.

(*@\textbf{3. Phase Construction}@*)
    Alternate anchors and transitions:
    - Anchors: key postures or feature values.
      (*@\textcolor{promptblue}{\# Values: high/low, minimum/maximum, true/false}@*)
    - Transitions: feature trends.
      (*@\textcolor{promptblue}{\# Trends: increasing/decreasing/stable/unknown}@*)

(*@\textbf{4. Rule Grounding}@*)
    Cite rule IDs for rule-supported phases. Mark
    inferred trends and explain uncertainties.

(*@\textbf{5. Coordinate Conventions}@*)
    - Image Y increases downward.
    - Relative Y = Y(first object) - Y(second object).
    - Ground height = Y(ground) - Y(object).

(*@\textbf{6. Output Format}@*)
    Return one JSON object with: movement, features, 
    sequence, boundary, uncertainties.
\end{lstlisting}

We design a generate--validate--repair loop to ensure TPP structural and logical consistency. The program checks feature definitions against the list, verifies rule references, and checks the alternating order of anchors and transitions. If validation fails, the program sends the TPP, error messages, and original inputs back to the LLM for correction. 

\noindent \textbf{Feature calibration.}
A TPP $\Phi$ defines the posture anchor and transition, with multiple candidate kinematic features for each transition. We use one or two annotated videos per movement for offline calibration. We automatically search for suitable features and matching parameters $\tau$ (Sec.~\ref{sec:method:perception}), starting with single-feature candidates and combining multiple features when needed to better identify rep boundaries. The selected configuration remains fixed during online rep segmentation.
We select kinematic features $\varphi$ from the original TPP $\Phi$ and matching parameters $\tau$ by maximizing F1, where $(\varphi^*, \tau^*) = \arg\max_{\varphi\subseteq\Phi,\,\tau}\mathrm{F1}(\varphi,\tau)$. The calibrated TPP is then defined as $\Phi^*=(\varphi^*,\tau^*)$.

\subsection{Perception and rep segmentation}
\label{sec:method:perception}
To address Challenge 2, we align rule-derived TPP with kinematic trends to locate rule-aligned rep boundaries and keyframes, rather than relying on periodic motion patterns~\cite{fieraru2021aifit, ji2026biocoach}. The segmentation module takes the calibrated TPP $\Phi^*$ and frame-level kinematic signals $F$ as inputs. $F$ is computed from human keypoints or object bounding boxes using the feature definitions in $R$. TPP anchors correspond to the start, end, and intermediate movement states specified by the rulebook.

To achieve automatic rep segmentation without manually selecting features or designing movement-specific rep patterns, we introduce a general matching function that can be applied to different movements by directly interpreting their corresponding TPPs. This function consists of two general components: trend processing and cycle matching.
The trend processing function smooths the signals and computes frame-to-frame measurement differences. Positive, negative, and zero differences indicate increasing, decreasing, and stable trends, respectively. Consecutive identical labels are merged into compact trend segments, converting continuous kinematic signals into discrete patterns for TPP matching.
The cycle matching function identifies candidate reps by matching the observed trend with the ordered transitions defined in the TPP. For multi-feature TPP, each transition uses a primary feature for phase localization and auxiliary features for trend confirmation. This helps suppress false detections when noise produces movement-like trends in a single feature. 
Since each transition connects consecutive anchors, matching their endpoints locates rep boundaries and rule-aligned keyframes. The perception and segmentation module only identifies reps, while a separate assessment module determines the validity of each rep.

\subsection{Rep evidence}
\label{sec:method:evidence}

To address Challenge 3, we construct compact, adaptive, and rule-linked evidence from localized keyframes rather than full video frames.
We organize evidence by rule category, pairing each requirement with relevant measurements.
BioCoach~\cite{ji2026biocoach} passes detected violations to a VLM, whereas our method lets the LLM directly assess validity using rule-linked measurements.
For each rep, the textual evidence is $e = [S, (C_i, M_i)]$, where $S$ is the keyframe skeleton, and $C_i$ and $M_i$ are the rules of the $i$-th category in $C$ and kinematic measurements. 
$S$ here gives the 2D positions of the 14 joints at each keyframe. 
We use the pose model's 2D coordinates $(x, y)$ and visibility scores, excluding depth estimates. Coordinates are centered at the hip midpoint, scaled by torso length, and low-visibility joints are marked unreliable.


Unlike rep segmentation using selected kinematic features from the calibrated TPP, evidence builder uses more kinematic features from $R$ (Sec.~\ref{sec:method:rulebook}) to provide assessment. For each feature, we provide its rule expression and corresponding measurements at rule-aligned keyframes. This enables automatic, movement-specific evidence construction without manual feature design.
Following posecodes~\cite{delmas2022posescript}, we assign each body part a kinematic category, such as deep-bent, half-bent, slightly-bent, or straight for the knee, with cut points at $100^\circ$, $140^\circ$, and $160^\circ$. We also record changes between keyframes and events such as the minimum knee angle. The cut points are not fitted to labels. Values within $8^\circ$ of a cut point are reported numerically and marked as borderline, allowing the judge to determine rule compliance directly from the measured angle.

Apparent depth varies with body proportions and camera viewpoint, so we contextualize measurements using two references. The self-reference compares a category-specific quantity, such as the hip-to-knee offset at the bottom, with the athlete's other reps in the same video, reporting their median and the current rep's rank. With the athlete and camera held fixed, this comparison helps control for body proportions and projection without labels. The class reference reports quartiles of the same quantity separately for passed and failed reps from training athletes. It is the only label-derived component and is used only where the class distributions overlap, such as deadlift lockout and the double-under rope rule. Additionally, for deadlift, whose standard refers to the bar, we additionally report the shoulder-to-bar offset, bar height, and hand-to-bar distance using barbell boxes detected around two keyframes~\cite{liu2024grounding}.
Each numerical value is reported with its unit and sign convention. 



\subsection{LLM assessment}
\label{sec:method:judge}

We use Qwen3.5-9B~\cite{qwen35} as the judge $f_\theta$, operating in text-only mode and adapted with LoRA~\cite{hu2022lora}. 
The system prompt assigns it the role of a certified judge evaluating one rep at a time and establishes a neutral prior: a category fails only when the evidence clearly demonstrates a violation and passes only when the evidence supports compliance. 
The evidence $e$ serves as the user prompt.


The judge returns a fixed four-line response with the decision first: \texttt{VERDICT} states the validity decision; \texttt{CHECKS} reports one status per category; \texttt{DESCRIPTION} summarizes the evidence in at most 45 words without evaluative language; and \texttt{EXPLANATION} explains, in at most 40 words, how the verdict follows from the standard and identifies any failed rules. During inference, descriptions and explanations are generated only for invalid reps to reduce unnecessary output tokens and inference latency.

Because generation is autoregressive, placing the verdict first has two effects. First, the verdict and checks are generated before any free-form text, so errors in description cannot influence these decisions. Second, the description and explanation are conditioned on the verdict, which means they explain a decision already made, rather than constitute the reasoning used to reach it. This order also makes the decision available within a few tokens and allows decoding to stop after \texttt{CHECKS} when only counting is required.


We fine-tune the judge on predicted segments from the training set to match test-time conditions. Training targets use the four-line format: \texttt{VERDICT} and \texttt{CHECKS} come from category labels, while \texttt{DESCRIPTION} and \texttt{EXPLANATION} come from annotators' written evidence. Because descriptive tokens dominate the targets, standard language-modeling loss may underweight validity decisions.
We therefore upweight decision-related tokens using
$\mathcal{L}(\theta) = -\frac{\sum_t \omega_t \log p_\theta(y_t \mid y_{<t}, e)}{\sum_t \omega_t}$, where $t$ indexes target tokens, with $\omega_t>1$ for tokens in the \texttt{VERDICT} and \texttt{CHECKS} lines and $\omega_t=1$ otherwise. We oversample examples with rare labels, as some categories fail in fewer than 4\% of reps. For each training prompt, we recompute the class reference excluding all reps from the corresponding athlete, preventing that athlete's labels from entering the reference.

\section{Experiment}
\label{sec:exp}

\subsection{Experimental setup}
\label{sec:exp:setup}

\noindent \textbf{Dataset.}
We evaluate our framework on three tasks: rep segmentation, rep counting, and rep validity assessment. 
For segmentation, we select rulebook-defined movements from MDL~\cite{sousa2026movement}, which contains self-recorded videos of 10 movements captured at different camera angles and distances. We manually annotate missing rep boundaries for seven movements according to the rulebook, for evaluation only. 
For rep counting, we evaluate on MDL and RepCountA~\cite{hu2022transrac}, selecting three movements covered by the rulebook: air squat, push-up, and pull-up. For rep validity assessment, we use CFRep~\cite{cfrep}, a dataset covering three movements with multiple reps per video and rep-level rule compliance annotations. We also use LLM-FMS~\cite{xing2025llm}, which evaluates movement requirements through keyframe-based VQA, and Fitness-AQA~\cite{parmar2022fitnessaqa}, which contains single-rep videos with corresponding knee and elbow error annotations for overhead presses.

\noindent \textbf{Models.}
For offline rulebook compilation, we use four generation models: GPT-6.1-Sol with low reasoning, GPT-6-Luna, GPT-5.4, and GPT-5.4-mini, with temperature 0. To select a reliable generation model, we use three LLM evaluators~\cite{saha2026kd}: Gemini 3.8 Flash, Gemini 4 Argon, and DeepSeek V4.1 Flash~\cite{xu2026deepseek}.
In rep segmentation, we use BlazePose~\cite{bazarevsky2020blazepose} for pose estimation and GDINO-Tiny~\cite{liu2024grounding} for equipment detection when needed. For LLM-FMS and Fitness-AQA datasets, we use Sapiens2-1B~\cite{sapiens2} for pose estimation.  
For rep validity assessment, we use Qwen3.5-9B~\cite{qwen35} as the judge with thinking disabled and greedy decoding, fine-tuned using LoRA~\cite{hu2022lora} ($r{=}16$, $\omega_t{=}8$, rare labels oversampled at most 8 times) on the training split only.
We set $\omega_t{=}8$ for decision-related tokens and oversample examples with rare labels by a factor of at most eight.   At inference, we disable thinking and use greedy decoding. We compare our method with three closed-source VLMs, i.e., Claude Sonnet 5.5~\cite{claudesonnet55}, Qwen3.8-Max~\cite{qwen38}, and MiniMax-M3~\cite{minimaxm3}, and four open-source VLMs, i.e., Qwen2.5-VL-7B~\cite{qwen25vl}, Qwen3-VL-8B~\cite{qwen3vl}, InternVL3.5-8B~\cite{internvl35}, and Qwen3.5-9B~\cite{qwen35}, using keyframes, rep clips, or all frames from each segment as visual input.


\noindent \textbf{Metrics.}
We evaluate rule mappings against the original rulebooks using Mean Weighted Score (MWS)~\cite{saha2026kd}, combining faithfulness, completeness, and internal consistency with weights of 0.4, 0.4, and 0.2, respectively.
For rep segmentation, we report micro-averaged F1 at temporal IoU (tIoU) thresholds of 0.30 and 0.50, based on one-to-one matching between predicted and ground-truth reps. 
For rep counting, we use normalized MAE (nMAE) and off-by-one accuracy (OBO). nMAE averages each video's absolute counting error divided by the ground-truth rep count. OBO measures the percentage of videos with an absolute counting error of at most one. For rep validity assessment, following~\cite{freitas2026vlmaqa}, we report rule-level balanced accuracy (BA) on LLM-FMS and BA per error on Fitness-AQA. 
For CFRep, predicted and annotated reps, valid or not, are matched one-to-one at temporal IoU $\geq\tau$, and a rep is a true positive only if it is both matched and judged valid. 
We report valid-rep F1 per movement and overall at $\tau{=}0.5$ and $0.7$, alongside invalid rep F1, with invalid reps as positives. 
Ablations also report validity accuracy and Disc.~BA, the BA over the four requirements with at least five examples per class. Confidence intervals come from paired bootstraps over videos (CFRep), subjects (LLM-FMS) and reps (Fitness-AQA).

\noindent \textbf{Hardware Environment.}
All training and evaluation are conducted on a workstation equipped with an NVIDIA RTX PRO 6000 Blackwell GPU (96\,GB).
In our collaborative deployment on a Jetson AGX Xavier and a GPU workstation, the Jetson segments reps from live video streams, while the workstation evaluates each completed rep. 

\begin{figure}[t]
    \centering
    \includegraphics[width=\linewidth]{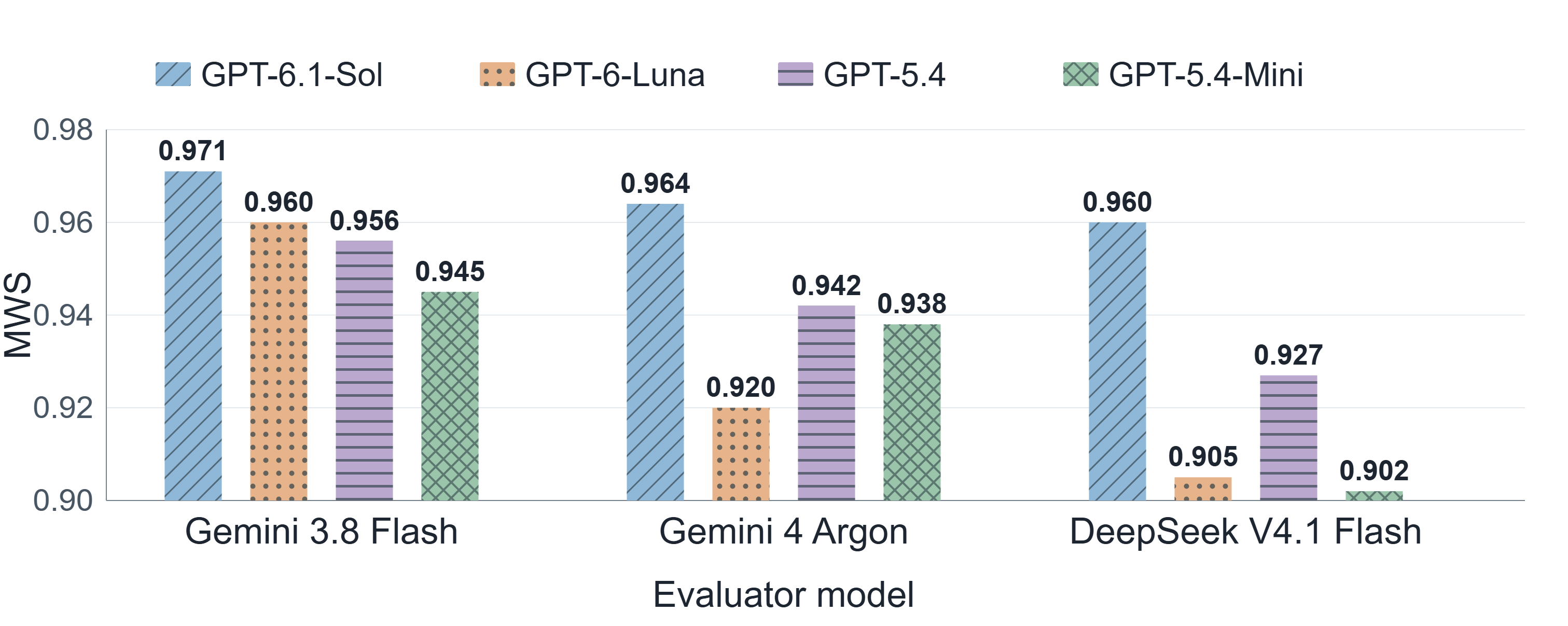}
    \caption{MWS of generation models assessed by LLM evaluators.}
    \label{fig:llm-semi}
\end{figure}
\begin{table}[t]
    \centering
    \caption{Rep segmentation comparison on MDL. Gaussian and EMA are peak/valley-based baselines for rep segmentation.}
    \label{tab:mdl_segmentation}
    \begingroup
    \footnotesize
    \setlength{\tabcolsep}{3pt}
    \renewcommand{\arraystretch}{1.08}
    \setlength{\aboverulesep}{1.5pt}
    \setlength{\belowrulesep}{1.5pt}

    \begin{tabular*}{\columnwidth}
        {@{\extracolsep{\fill}}lccccc@{}}
        \toprule
        & \multicolumn{2}{c}{Evaluation Details}
        & \multicolumn{3}{c}{F1 Score $\uparrow$} \\
        \cmidrule{2-3}\cmidrule{4-6}

        Movement & \# Reps & tIoU
        & Gaussian
        & EMA
        & \textbf{\model{}} \\
        \midrule

        Deadlift & 385 & \multirow{2}{*}{0.30}
        & 0.832 & 0.921 & \textbf{0.982} \\

        Shoulder press & 387 &
        & 0.965 & 0.927 & \textbf{0.983} \\

        \arrayrulecolor{black!25}
        \specialrule{0.3pt}{2pt}{2pt}
        \arrayrulecolor{black}

        Air squat & 738 & \multirow{2}{*}{0.50}
        & 0.832 & 0.971 & \textbf{0.977} \\

        Other 7 & 45 &
        & 0.860 & 0.833 & \textbf{1.000} \\

        \bottomrule
    \end{tabular*}

    \par\vspace{2pt}
    \begin{minipage}{\columnwidth}
        \scriptsize\raggedright
        Other 7: overhead squat, box jump, pull-up, push-up,
        thruster, stationary lunge, and burpee.
        \model{} achieves an F1 score of 1 on each of the seven movements.
    \end{minipage}
    \endgroup
\end{table}

\subsection{Results}
\label{sec:results}
\begin{table}[t]
\centering
\caption{Rep counting results on RepCountA and MDL.}
\label{tab:repcount_mdl_overall}
\begingroup
\footnotesize
\setlength{\tabcolsep}{4pt}
\renewcommand{\arraystretch}{0.9}
\setlength{\aboverulesep}{1.5pt}
\setlength{\belowrulesep}{1.5pt}
\begin{tabular*}{\columnwidth}{@{\extracolsep{\fill}}lcccc@{}}
\toprule
Method & \multicolumn{2}{c}{RepCountA} & \multicolumn{2}{c}{MDL} \\
\cmidrule(lr){2-3}\cmidrule(lr){4-5}
 & nMAE$\downarrow$ & OBO$\uparrow$ & nMAE$\downarrow$ & OBO$\uparrow$ \\
\midrule
RepNet~\cite{dwibedi2020counting} & 0.287 & 0.453 & 0.200 & 0.592 \\
RACnet~\cite{luo2024rethinking} & 0.409 & 0.453 & 0.468 & 0.183 \\
DeTRC~\cite{ma2026efficient} & 0.359 & 0.547 & 0.098 & 0.859 \\
ESCounts~\cite{sinha2024every} & 0.292 & 0.566 & 0.110 & 0.859 \\
IVAC-P$^2$L~\cite{wang2025ivac} & 0.490 & 0.358 & 0.408 & 0.225 \\
\midrule
\textbf{\model{} (Ours)} & \textbf{0.222} & \textbf{0.604} & \textbf{0.035} & \textbf{0.930} \\
\bottomrule
\end{tabular*}
\endgroup
\end{table}

\noindent \textbf{Rule mapping.}
To select a reliable generation model, we compare four models in mapping movement standards into structured rules. Three LLM evaluators are used to calculate MWS. As shown in Fig.~\ref{fig:llm-semi}, GPT-6.1-Sol achieves the highest MWS across all three LLM evaluators. While the rankings of other models vary, GPT-6.1-Sol consistently ranks first. These results support its selection as the rule generation model for the rule mapping and formalization stages.

\begin{table*}[t]
\caption{Results of rep analysis and assessment. We compare a text-only judge (Qwen3.5-9B) using rule-linked evidence with VLMs using images (Img). All VLMs are evaluated zero-shot with the same rules and instructions as our judge, without model-specific prompt tuning. CFRep is evaluated on predicted segments (Sec.~\ref{sec:exp}), with all frames of each segment provided to the VLMs. Shading indicates the \colorbox{blue!16}{best} and \colorbox{blue!6}{second-best} results. 
}
\label{tab:main}
\centering
\setlength{\tabcolsep}{2.4pt}
\renewcommand{\arraystretch}{1.12}
\resizebox{\textwidth}{!}{%
\begin{tabular}{@{}l c cccccccc cccccccc ccc@{}}
\toprule
 & &
 \multicolumn{8}{c}{\textbf{CFRep} (segmentation $\rightarrow$ judgment)}
 & \multicolumn{8}{c}{\textbf{LLM-FMS} (BA $\uparrow$)}
 & \multicolumn{3}{c}{\textbf{Fitness-AQA} OHP (BA $\uparrow$)} \\
\cmidrule(lr){3-10}
\cmidrule(lr){11-18}
\cmidrule(l){19-21}

 & &
 \multicolumn{3}{c}{Per Movement}
 & \multicolumn{3}{c}{Overall}
 & \multicolumn{2}{c}{Valid-rep Count}
 & \multicolumn{8}{c}{}
 & \multicolumn{3}{c}{} \\
\cmidrule(lr){3-5}
\cmidrule(lr){6-8}
\cmidrule(lr){9-10}

 & &
 \multicolumn{3}{c}{Valid F1@0.5 $\uparrow$}
 & Valid $\uparrow$
 & Valid $\uparrow$
 & Invalid $\uparrow$
 & \multicolumn{2}{c}{}
 & \multicolumn{8}{c}{}
 & \multicolumn{3}{c}{} \\
\cmidrule(lr){3-5}
\cmidrule(lr){6-8}

Method & Input
& Squat & Deadlift & DU
& F1@0.5 & F1@0.7 & F1@0.5
& nMAE$\downarrow$ & OBO$\uparrow$
& DS & HS & ILL & SM & ASLR & TSPU & RS & Avg
& Knees & Elbows & Avg \\
\midrule

\multicolumn{21}{@{}l}{\textit{\color{black!55}Closed-source VLMs}} \\

Claude Sonnet 5.5~\cite{claudesonnet55}
& Img
& 0.867 & 0.866 & 0.712
& 0.816 & 0.781 & 0.315
& 0.400 & 0.316
& 0.445 & 0.641 & 0.506 & 0.438
& 0.422 & 0.629 & 0.541 & 0.513
& \cellcolor{blue!6}0.747 & 0.513
& \cellcolor{blue!6}0.630 \\

Qwen3.8-Max~\cite{qwen38}
& Img
& 0.877 & 0.866 & 0.800
& 0.847 & 0.810 & 0.154
& 0.431 & 0.263
& 0.405 & 0.570 & 0.638
& \cellcolor{blue!6}0.464
& 0.348 & 0.627 & 0.546 & 0.511
& 0.543 & 0.500 & 0.521 \\

MiniMax-M3~\cite{minimaxm3}
& Img
& \cellcolor{blue!6}0.886 & 0.873 & 0.649
& 0.813 & 0.772 & 0.419
& \cellcolor{blue!6}0.282
& \cellcolor{blue!6}0.368
& 0.411 & 0.566 & 0.540 & 0.432
& 0.336 & 0.544 & 0.557 & 0.490
& 0.507 & 0.496 & 0.501 \\

\midrule
\multicolumn{21}{@{}l}{\textit{\color{black!55}Open-source VLMs, 7--9B}} \\

Qwen2.5-VL-7B~\cite{qwen25vl}
& Img
& 0.847 & 0.866 & 0.777
& 0.827 & 0.790 & 0.098
& 0.461 & 0.211
& 0.401 & 0.539 & 0.492 & 0.333
& 0.333 & 0.555 & 0.511 & 0.453
& 0.532 & 0.511 & 0.522 \\

Qwen3-VL-8B~\cite{qwen3vl}
& Img
& 0.876 & 0.866
& \cellcolor{blue!6}0.835
& \cellcolor{blue!6}0.859
& \cellcolor{blue!6}0.821
& 0.352 & 0.351 & 0.316
& 0.370 & 0.553 & 0.562 & 0.333
& 0.333 & 0.500 & 0.497 & 0.453
& 0.710 & 0.450 & 0.580 \\

InternVL3.5-8B~\cite{internvl35}
& Img
& 0.883
& \cellcolor{blue!6}0.919
& 0.364 & 0.778 & 0.731 & 0.548
& 0.398 & 0.316
& 0.407 & 0.536 & 0.500
& \cellcolor{blue!16}\textbf{0.500}
& 0.293 & 0.470 & 0.515 & 0.467
& 0.569 & 0.498 & 0.533 \\

Qwen3.5-9B~\cite{qwen35}
& Img
& 0.876 & 0.866 & 0.761
& 0.840 & 0.799 & 0.462
& 0.335 & \cellcolor{blue!6}0.368
& 0.390 & 0.540 & 0.499 & 0.375
& 0.333 & 0.510 & 0.504 & 0.453
& 0.500 & 0.480 & 0.490 \\

\midrule
\rowcolor{orange!9}
\multicolumn{21}{@{}l}{\textit{\color{black!55}\model{}: Rule-linked evidence referee, Qwen3.5-9B text-only}} \\

\rowcolor{orange!9}
\model{} (zero-shot)
& Evidence
& 0.704 & 0.782 & 0.804
& 0.764 & 0.727
& \cellcolor{blue!6}0.567
& 0.409 & \cellcolor{blue!6}0.368
& \cellcolor{blue!6}0.752
& \cellcolor{blue!6}0.724
& \cellcolor{blue!6}0.769
& 0.347
& \cellcolor{blue!6}0.839
& \cellcolor{blue!16}\textbf{0.788}
& \cellcolor{blue!6}0.775
& \cellcolor{blue!6}0.717
& 0.570
& \cellcolor{blue!6}0.561
& 0.566 \\

\rowcolor{orange!9}
\textbf{\model{} (LoRA)}
& Evidence
& \cellcolor{blue!16}\textbf{0.957}
& \cellcolor{blue!16}\textbf{0.923}
& \cellcolor{blue!16}\textbf{0.880}
& \cellcolor{blue!16}\textbf{0.921}
& \cellcolor{blue!16}\textbf{0.879}
& \cellcolor{blue!16}\textbf{0.769}
& \cellcolor{blue!16}\textbf{0.154}
& \cellcolor{blue!16}\textbf{0.789}
& \cellcolor{blue!16}\textbf{0.773}
& \cellcolor{blue!16}\textbf{0.753}
& \cellcolor{blue!16}\textbf{0.770}
& 0.387
& \cellcolor{blue!16}\textbf{0.863}
& \cellcolor{blue!6}0.779
& \cellcolor{blue!16}\textbf{0.860}
& \cellcolor{blue!16}\textbf{0.754}
& \cellcolor{blue!16}\textbf{0.794}
& \cellcolor{blue!16}\textbf{0.785}
& \cellcolor{blue!16}\textbf{0.790} \\


\bottomrule
\end{tabular}}

\vspace{2pt}
\parbox{\textwidth}{%
\scriptsize
\textit{Abbreviations:}
DU = Double-Under;
DS = Deep Squat;
HS = Hurdle Step;
ILL = In-Line Lunge;
SM = Shoulder Mobility;
ASLR = Active Straight Leg Raise;
TSPU = Trunk Stability Push-Up;
RS = Rotary Stability.
}
\end{table*}

\begin{table}[t]
    \centering
    \caption{Rulebook ablation results measured by MWS, using GPT-6.1-Sol as the generator and three LLM evaluators.}
    \label{tab:ablation_rulebook}
    \footnotesize
    \setlength{\tabcolsep}{3pt}
    \begin{tabular*}{\columnwidth}{@{\extracolsep{\fill}}lccc@{}}
        \toprule
        Method & \shortstack{Gemini\\3.8 Flash}
               & \shortstack{Gemini\\4 Argon}
               & \shortstack{DeepSeek\\V4.1 Flash} \\
        \midrule
        Zero-shot LLM & 0.702 & 0.629 & 0.556 \\
        \textbf{Rulebook-guided LLM (Ours)} & \textbf{0.971} & \textbf{0.964} & \textbf{0.960} \\
        \bottomrule
    \end{tabular*}
\end{table}
\noindent \textbf{Rep segmentation.}
We evaluate~\model{} on 10 MDL movements against two baselines. The Gaussian baseline follows BioCoach~\cite{ji2026biocoach}, using Gaussian smoothing and peak/valley detection. The EMA baseline replaces Gaussian smoothing with exponential moving average smoothing. 
Since MDL annotations differ from rulebook-defined boundaries for deadlift and shoulder press, we use tIoU thresholds of 0.30 for these movements and 0.50 for the others.
As shown in Tab.~\ref{tab:mdl_segmentation}, \model{} outperforms both baselines on the three reported movements and on average across the other seven. Baseline methods can detect rep cycles but not identify rulebook-defined rep boundaries. This mismatch may affect keyframe extraction and validity assessment.
Our automated rep segmentation achieves F1 scores above 0.97 on three major movements and 1.0 on the remaining seven, demonstrating its effectiveness and suggesting generalizability despite limited test samples.

\noindent \textbf{Rep count.}
We evaluate rep counting performance on the RepCountA test split and MDL datasets, comparing~\model{} with five representative methods. 
Except for RepNet, all baselines were trained on RepCountA and evaluated zero-shot on MDL without fine-tuning.
As shown in Tab.~\ref{tab:repcount_mdl_overall}, \model{} achieves the lowest nMAE and highest OBO on both datasets. The stronger performance on MDL results from clearer body visibility, enabling more stable kinematic signals.
Compared with the best-performing baselines on RepCountA, \model{} achieves a 22.7\% relative reduction in rep counting nMAE and an absolute improvement of 3.8 points in OBO. Unlike the baselines, our method automatically derives kinematic features and TPP from the rulebook, showing the effectiveness of rule-aligned rep counting.

\noindent \textbf{Rep validity evaluation.}
As shown in Tab.~\ref{tab:main}, \model{} achieves the best overall performance across all three benchmarks. On CFRep, \model{} outperforms the best VLMs by 6.2 and 22.1 points in overall valid F1 ($\tau=0.5$) and invalid F1, respectively. The larger invalid F1 gain reflects the VLMs' bias toward valid predictions, yielding valid-rep F1 scores close to the all-valid baseline (0.838). \model{} also reduces nMAE from 0.282 to 0.154 and improves OBO from 0.368 to 0.789. 
Although rule-linked evidence provides the necessary information, the zero-shot~\model{} struggles to interpret and combine it reliably (Sec.~\ref{sec:exp:ablation}). Fine-tuning improves the model's ability to use this evidence for accurate assessment.
On LLM-FMS, our method outperforms the best-performing VLM by 24.1 points in average BA (0.754 vs.\ 0.513). On Fitness-AQA, it improves BA by 4.7 and 27.2 points for knee and elbow assessment, respectively. These results suggest that general-purpose VLMs can recognize actions but may struggle to detect subtle violations. Instead, \model{} aligns rulebooks with videos to construct compact, rule-linked evidence for accurate and consistent LLM assessment.

\subsection{Ablation study}
\label{sec:exp:ablation}
\noindent \textbf{Zero-shot LLM vs. Rulebook-aligned LLM.} To evaluate whether the internal movement knowledge of LLMs can reliably generate rule mappings for TPP construction, we compare zero-shot LLM and rulebook-aligned settings. Both use GPT-6.1-Sol to generate mappings for 11 movements from the MDL and CFRep datasets. Zero-shot LLM uses only movement names and output-format requirements, while rulebook-aligned additionally uses rules and definitions. Both settings are evaluated using the same criteria. As shown in Tab.~\ref{tab:ablation_rulebook}, rulebook-aligned LLM consistently outperforms zero-shot LLM across all three evaluators. 
Tab.~\ref{fig:mapping-examples} illustrates two examples. For box jump, zero-shot LLM generates conditions similar to the rulebook definitions. However, for movements such as thruster, it produces incorrect start and end conditions that differ from the rulebook. Such errors can affect both rep segmentation and validity assessment, showing that LLM knowledge alone cannot reliably recover rulebook requirements.

\begin{table}[t]
\begingroup

\caption{Qualitative comparison of zero-shot and rulebook-aligned movement conditions.
}
\label{fig:mapping-examples}
\definecolor{caseCorrect}{HTML}{14632F}
\definecolor{caseIncorrect}{HTML}{A3201A}
\definecolor{caseHeader}{HTML}{2B2B2B}
\definecolor{caseBoxTitle}{HTML}{BBD2F3}
\definecolor{caseBoxBody}{HTML}{DCE8FA}
\definecolor{caseThrusterTitle}{HTML}{AEE0DC}
\definecolor{caseThrusterBody}{HTML}{D6F0EE}
\definecolor{casePushTitle}{HTML}{D2C5EF}
\definecolor{casePushBody}{HTML}{E8E1F7}
\newcommand{\caseWrong}[1]{\textcolor{caseIncorrect}{\ensuremath{\scriptstyle\times}\nobreak\,#1}}
\noindent
\begin{minipage}{\linewidth}
\scriptsize
\setlength{\tabcolsep}{2pt}
\renewcommand{\arraystretch}{0.95}
\begin{tabularx}{\linewidth}{>{\raggedright\arraybackslash}X >{\raggedright\arraybackslash}X}
\rowcolor{caseHeader}
\textcolor{white}{\textbf{Zero-shot LLM}} &
\textcolor{white}{\textbf{Rulebook-aligned LLM}} \\
\rowcolor{caseBoxTitle}
\multicolumn{2}{c}{\textbf{Good case: Box jump}} \\
\rowcolor{caseBoxBody}
\textbf{Start:} \textcolor{caseCorrect}{Both feet on the floor.} &
\textbf{Start:} \textcolor{caseCorrect}{Both feet on the ground.} \\
\rowcolor{caseBoxBody}
\textbf{End:} \textcolor{caseCorrect}{Both feet on the box; hips and knees fully extended.} &
\textbf{End:} \textcolor{caseCorrect}{Both feet on the box; hips and knees fully extended.} \\
\rowcolor{caseBoxBody}
\textbf{Requirement:} \textcolor{caseCorrect}{Jump onto the box with both feet taking off together.} &
\textbf{Requirement:} \textcolor{caseCorrect}{Jump onto the box with simultaneous two-foot takeoff.} \\
\rowcolor{caseThrusterTitle}
\multicolumn{2}{c}{\textbf{Bad case: Thruster}} \\
\rowcolor{caseThrusterBody}
\textbf{Start:} \caseWrong{Hips and knees extended.} &
\textbf{Start:} \textcolor{caseCorrect}{Full squat; hip crease below the top of the knee.} \\
\rowcolor{caseThrusterBody}
\textbf{End:} Barbell overhead; \caseWrong{must align vertically over the body's middle.} &
\textbf{End:} Object above the head; \textcolor{caseCorrect}{may be in front of, directly over, or behind the head's center.} \\
\end{tabularx}
\end{minipage}
\endgroup
\end{table}
\begin{table}[t]
\centering
\caption{Evidence form and adaptation on CFRep ($\tau{=}0.5$). S: keyframe skeleton;  M: kinematic measurements (Sec.~\ref{sec:method:evidence}). C only: the rule mapping text $C$ (Sec.~\ref{sec:method:rulebook}). Img: keyframe images, read by Qwen3.5-9B as a VLM. Rows above the line describe deadlift lock-out by the knee angle at the last frame, the last row by the torso inclination.}
\label{tab:abl:evidence}
\setlength{\tabcolsep}{2pt}
\renewcommand{\arraystretch}{0.92}
\footnotesize
\begin{tabular*}{\columnwidth}{@{\extracolsep{\fill}}l ccc ccc@{}}
\toprule
 & \multicolumn{3}{c}{Zero-shot} & \multicolumn{3}{c}{LoRA} \\
\cmidrule(lr){2-4}\cmidrule(l){5-7}
Evidence & Disc. & Acc & F1 & Disc. & Acc & F1 \\
\midrule
Img only (keyframes) & 0.496 & 0.604 & 0.711 & 0.609 & 0.749 & 0.849 \\
S only & 0.464 & 0.318 & 0.121 & 0.511 & 0.708 & 0.794 \\
C only & 0.500 & 0.278 & 0.000 & 0.500 & 0.722 & 0.838  \\
M only & \textbf{0.707} & 0.675 & 0.743 & 0.742 & 0.788 & 0.849 \\
M+Img & 0.691 & 0.651 & 0.718 & 0.691 & 0.796 & 0.860 \\
S+M & 0.661 & 0.639 & 0.705 & 0.779 & 0.816 & 0.871 \\
S+M+Img & 0.634 & 0.573 & 0.630 & 0.725 & 0.808 & 0.866 \\
\midrule
\rowcolor{orange!9}S+M+C (\model{}) & 0.690 & \textbf{0.694} & \textbf{0.764} & \textbf{0.803} & \textbf{0.882} & \textbf{0.921} \\
\bottomrule
\end{tabular*}
\end{table}

\noindent \textbf{Evidence form and adaptation.} Tab.~\ref{tab:abl:evidence} compares evidence forms, each evaluated zero-shot and with LoRA. All scores are Disc.~BA unless noted. 
\emph{Img only} is at chance zero-shot (0.496) and reaches 0.609 with LoRA. \emph{S only} stays near chance in both settings (0.464 and 0.511). \emph{C only} gives the judge the rulebook text $C$ and no evidence of the rep, so it is at chance by construction (0.500), with the zero-shot judge rejecting every rep and the LoRA judge accepting every rep. Against this floor, \emph{M only} gives the largest gain, 20.7 points zero-shot (0.707) and 24.2 with LoRA (0.742). Zero-shot, every channel added to M lowers the score (0.691 with images, 0.661 with the skeleton and 0.634 with both), which suggests that a frozen judge struggles to integrate different types of evidence without training. LoRA resolves this for the skeleton, where \emph{S+M} gains 3.7 points over M (0.779), but not for images, which lower M to 0.691 and S+M to 0.725. The rows so far measure deadlift lock-out by the knee angle at the final frame, which misses the annotators' criterion of standing fully upright and is vulnerable to occlusion. Replacing it with the most upright torso inclination, \model{} (\emph{S+M+C}) raises Disc.~BA from 0.779 to 0.803 and F1 from 0.871 to 0.921. These results highlight the effectiveness of compact, rule-linked evidence and LoRA fine-tuning for integrating multiple evidence types.

\subsection{Efficiency analysis}
\label{sec:exp:cost}
\begin{figure}[t]
\centering
\includegraphics[width=\linewidth]{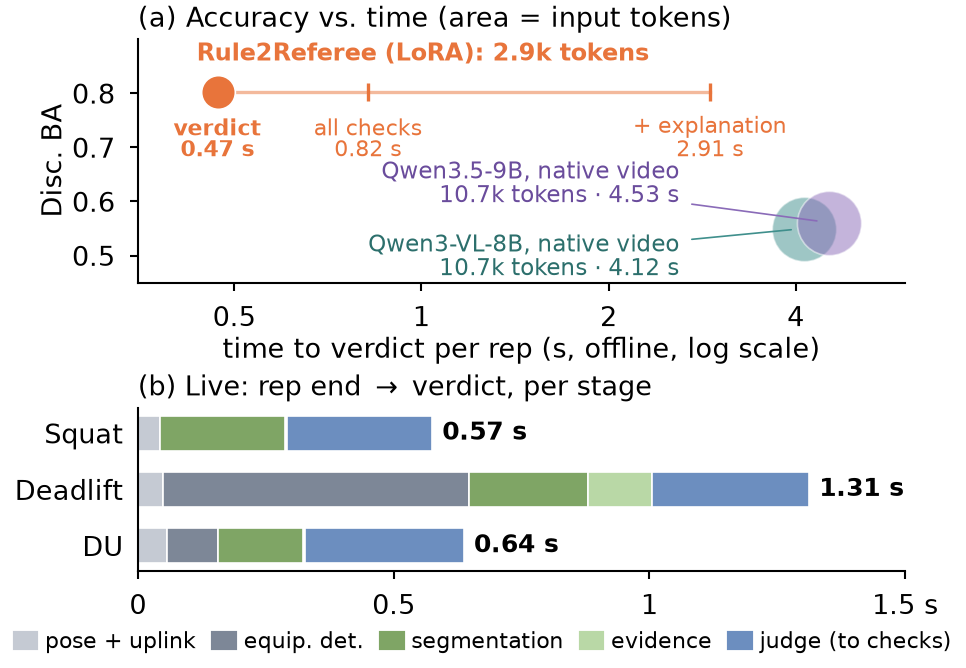}
\caption{Cost and latency per judged rep on CFRep. (a) Offline, test split (one RTX PRO 6000, every judge uses 16--24\,GB); VLMs give the verdict as the last JSON field, whereas ours outputs it first. (b) Live streaming latency (collaborative deployment), from the end of a rep to its verdict; mean over the 45 reps of three sets.}
\label{fig:cost}
\end{figure}
\suppressfloats[t]
We evaluate the efficiency of~\model{}'s online assessment by measuring LLM token consumption and inference latency in a collaborative deployment on a Jetson AGX Xavier and a GPU workstation.
As shown in Fig.~\ref{fig:cost}a, \model{} achieves 3.7× lower token consumption than VLMs processing video (2.9k vs. 10.7k), while achieving higher Disc.~BA.
The VLMs generate about 150 reasoning tokens before reaching a verdict (4.1--4.5\,s), whereas our judge outputs the verdict at approximately the sixth token (0.47\,s) and completes all requirement checks by 0.82\,s. With greedy decoding, generation can stop after the checks without affecting the verdict.
In our collaborative deployment (Fig.~\ref{fig:cost}b), the verdict arrives 0.57--1.31\,s after a rep ends. Most of this time is spent in the judge and the segmenter, and the deadlift adds 0.6\,s for the barbell detector. The supplementary material gives the deployment details.

\section{Conclusion}
We presented~\model{}, an efficient referee framework for functional fitness that aligns rulebooks with movement videos. It automatically compiles the rulebook into a TPP, then matches it with kinematic trends to locate rep boundaries and rule-aligned keyframes, and constructs rule-linked evidence for accurate, efficient, and consistent rep assessment. Experiments across multiple datasets show strong performance in rep segmentation, counting, and validity assessment. Notably, \model{} outperformed evaluated video-based VLMs with fewer input tokens, and a collaborative deployment on Jetson AGX Xavier and a GPU workstation demonstrates practical feasibility. Our framework provides a foundation for extending rulebook-based movement assessment to other domains, including clinical rehabilitation and competitive sports.

{\footnotesize
  \bibliographystyle{ieeenat_fullname}
  \bibliography{main}
}
\end{document}